\documentclass[10pt,twocolumn,letterpaper]{article}

\usepackage{wacv} 

\usepackage{todonotes}
\setuptodonotes{inline}
\usepackage{multirow}
\usepackage{colortbl}
\definecolor{tableband}{gray}{0.93}
\newcommand{\lam}{\lambda}
\usepackage{algorithm}
\usepackage{amsthm,amsmath}
\usepackage{etoolbox}
\usepackage[noend]{algpseudocode}
\definecolor{wacvblue}{rgb}{0.21,0.49,0.74}
\usepackage[pagebackref,breaklinks,colorlinks,allcolors=wacvblue]{hyperref}

\theoremstyle{plain}
\newtheorem{theorem}{Theorem}

\newtheorem{proposition}[theorem]{Proposition}

\newtheorem{corollary}[theorem]{Corollary}
\DeclareMathOperator*{\argmin}{arg\,min}

\def\wacvPaperID{35}
\def\confName{WACV}
\def\confYear{2027}

\title{Velocity Re-estimation Amplifies Motion Forecasting Errors\\under Tracking Noise}

\author{Shaoyue Feng$^{1}$, Menglu Wang$^{2}$, Xinyu Chen$^{1}$, HanQin Cai$^{1}$\\
$^{1}$University of Central Florida, USA\qquad $^{2}$UCSI University, Malaysia}

\begin{document}
\maketitle
\begin{abstract}
Motion forecasting benchmarks often use offline-refined agent histories, whereas deployed systems rely on online tracking. Using Motion Transformer (MTR) on the Waymo Open Motion Dataset, we investigate how velocity re-estimation amplifies tracking errors in motion forecasting. We construct a structured, temporally correlated synthetic corruption model, compare its induced velocity-error magnitudes with published detector velocity errors, and derive closed-form expressions for error propagation into velocity, acceleration, and constant-velocity extrapolation. Under this model, paired input interventions on clean-trained MTR yield relative mAP reductions of 28.1\% for re-estimated velocities and derived accelerations with clean positions, versus 4.0\% for perturbed positions with clean velocities at $\lambda=0.5$. Training on an equal mixture of clean and corrupted histories improves robustness without architectural changes. It increases mAP at the default severity from 0.087 to 0.163 and mean mAP across the selected evaluation severities from 0.196 to 0.230, while matching the baseline clean-input mAP of 0.277.

\end{abstract}

\begin{figure*}[t]
\centering
\includegraphics[width=\textwidth]{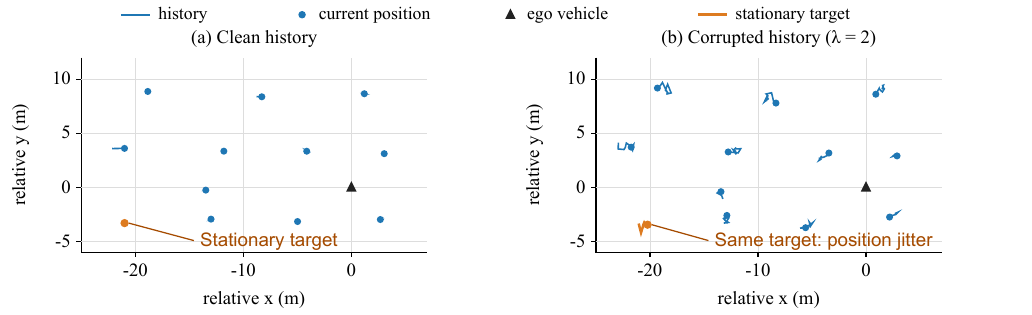}
\caption{WOMD histories at the same spatial scale, without noise ($\lambda=0$) and with synthetic tracking noise ($\lambda=2$), where $\lambda$ is the dimensionless noise severity. Lines trace past positions, circles mark current positions, and the triangle marks the ego vehicle. Jitter makes the highlighted stationary agent appear to move.}
\label{fig:qual}
\end{figure*}

\section{Introduction}
\label{sec:intro}

Motion forecasting supports autonomous driving by anticipating how surrounding road users may move before the vehicle brakes, yields, or merges. Reliable predictions are particularly important in urban environments, where vehicles, pedestrians, and cyclists interact in close proximity. Forecasters rely on motion histories constructed by perception and tracking systems, and errors in these histories can affect the predictions available to a planner. Understanding how tracking uncertainty propagates into forecasting is therefore important for assessing prediction reliability and identifying where improvements to the tracking-forecasting interface are most needed.

Modern forecasters model agent interactions, road geometry, and multiple plausible futures. However, uncertainty about future behavior differs from uncertainty about an agent's current motion state. Histories in the Waymo Open Motion Dataset (WOMD)~\cite{ettinger2021womd} benefit from offboard perception using the full sequence~\cite{qi2021offboard}, whereas deployed trackers estimate states causally from observations available at each time step. Performance on offline refined histories consequently provides an incomplete picture of forecasting under online tracking errors. Existing studies examine robustness to corrupted observations, forecasting from imperfect detections, and state-uncertainty propagation~\cite{munoz2023robustness,weng2022whose,ivanovic2022propagating}. These efforts motivate a complementary question: \textit{Through which input pathways do tracking errors degrade a learned forecaster?}


Position and motion estimates are coupled, making this question difficult to answer from aggregate performance changes alone. Small fluctuations in a stationary vehicle's estimated position can produce apparent velocity when differenced over a short sampling interval. The histories in \cref{fig:qual} illustrate the position jitter underlying this effect. Further differencing to construct acceleration features can amplify the uncertainty again. Position perturbations can therefore affect forecasting through both spatial displacement and a motion-estimation pathway involving velocity and its derived features. Error propagation analysis characterizes the magnitude of this amplification but does not determine how a learned forecaster responds. Controlled input interventions are needed to distinguish the effects of spatial displacement from those of re-estimated motion.


We investigate these pathways using Motion Transformer (MTR)~\cite{shi2022mtr} on WOMD. We construct a structured, temporally correlated corruption model, compare its induced velocity-error magnitudes with published detector velocity errors, and derive closed-form expressions for propagation into velocity, acceleration, and extrapolated motion. Paired interventions hold either positions or velocities clean to separate the effects of position perturbations from those of velocity re-estimation. Under the evaluated corruption model, the velocity re-estimation pathway dominates MTR's degradation. We evaluate training on clean and corrupted histories as a practical response to this sensitivity. A balanced mixture improves robustness while matching the clean-trained model's clean-input mAP. These results connect the construction of motion histories to forecasting reliability and motivate evaluating the tracking-forecasting interface beyond position accuracy alone.



\subsection{Related work and contributions}
\label{sec:related}


\noindent\textbf{Motion forecasting and spatiotemporal modeling.}
MTR/MTR++~\cite{shi2022mtr,shi2024mtrpp}, Wayformer~\cite{nayakanti2023wayformer}, QCNet~\cite{zhou2023qcnet}, Scene Transformer~\cite{ngiam2022scenetransformer}, and MotionLM~\cite{seff2023motionlm} encode agent histories and scene context to model interactions and multiple possible futures. Related spatiotemporal work studies traffic-data reconstruction~\cite{chen2024laplacian}, interpretable kernel learning~\cite{chen2025correlating}, and dynamic pattern discovery~\cite{chen2025dynamic}. Our study examines the tracking--forecasting interface through controlled input interventions on MTR.

\noindent\textbf{Offline histories and online tracking.}
Offline perception can use the full sequence to refine agent states~\cite{ettinger2021womd,qi2021offboard}, while online systems use causal tracking~\cite{weng20203d} or sensor-based velocity estimation~\cite{yin2021centerpoint}. nuScenes velocity errors~\cite{caesar2020nuscenes,huang2021bevdet} provide magnitude references for our synthetic severity scale. These values contextualize the perturbation magnitudes, while sensitivity experiments examine how temporal error correlation affects forecasting degradation.

\noindent\textbf{Forecasting from imperfect perception.}
Prior approaches incorporate detection affinities~\cite{weng2022whose}, propagate state uncertainty~\cite{ivanovic2022propagating}, or improve robustness to incomplete tracking histories~\cite{song2021prime}. Another approach combines Gaussian observation representations with temporally correlated perturbations and distillation from a teacher trained on clean histories~\cite{dasilva2026uncertainty}. EgoTraj-Bench~\cite{liu2025egotraj} evaluates pedestrian forecasting using noisy histories extracted from real ego-view videos and paired with clean bird's-eye-view trajectories. End-to-end models~\cite{gu2023vip3d,hu2023uniad} and test-time adaptation~\cite{park2024t4p} address complementary aspects of the prediction pipeline. We separate the effects of position perturbations from those of the motion estimates derived from them.

\noindent\textbf{Robustness evaluation.}
Trajectory-prediction studies examine observation perturbations and training-based mitigation~\cite{munoz2023robustness}, sensitivity to noisy object states~\cite{salehi2026mind}, non-causal agent removal~\cite{roelofs2022causalagents}, and adversarial attacks~\cite{zhang2022adversarial,cao2022advdo}. Broader corruption benchmarks assess classification and detection robustness~\cite{hendrycks2019benchmarking,dong2023benchmarking}. We complement these evaluations by combining temporally correlated tracking errors with analytical error propagation and paired position-velocity interventions. This combination distinguishes spatial displacement from the velocity re-estimation pathway, connecting measured forecasting degradation to the construction of motion-state features.

\noindent\textbf{Contributions.} 
Our main contributions are threefold:
\begin{itemize}
    \item A structured, reproducible tracking-noise model and closed-form analysis tracing position uncertainty into velocity, acceleration, and extrapolated motion.

    \item A paired intervention study identifying velocity re-estimation as the dominant degradation pathway in MTR under the evaluated corruption model. At $\lambda=0.5$, re-estimated velocity and derived acceleration with clean positions reduce mAP by 28.1\%, compared with 4.0\% for position perturbations with clean velocities.

    \item An evaluation of balanced training on clean and corrupted histories as a practical robustness strategy. Without architectural changes, it retains clean-input mAP at 0.277, improves mAP at the default severity from 0.087 to 0.163, and raises mean mAP across $\lambda\in\{0,0.25,0.5,1\}$ from 0.196 to 0.230, an improvement of approximately 18\%.
\end{itemize}

\section{Problem formulation}
\label{sec:model}

\begin{table*}[t]
\centering\small
\setlength{\tabcolsep}{3pt}
\renewcommand{\arraystretch}{1.08}
\begin{tabular*}{\textwidth}{@{\extracolsep{\fill}}lll@{\hspace{14pt}}lll@{}}
\toprule
\rowcolor{tableband}
\multicolumn{3}{l}{\textbf{Scene and model}} & \multicolumn{3}{l}{\textbf{Noise processes}}\\
\textbf{Symbol} & \multicolumn{2}{l}{\textbf{Meaning}} & \textbf{Symbol} & \multicolumn{2}{l}{\textbf{Meaning}}\\
$t,\ \Delta t$ & \multicolumn{2}{l}{History frames $-10,\ldots,0$, interval 0.1\,s} & $\boldsymbol\epsilon_i^t,\ \zeta_i^t$ & \multicolumn{2}{l}{AR(1) position and heading noise, unit variance}\\
$s_i^t$ & \multicolumn{2}{l}{Agent state $(\mathbf p_i^t,\theta_i^t,\mathbf v_i^t,\mathbf b_i,m_i^t)$} & $\boldsymbol\eta_i^t,\nu_i^t,\boldsymbol\xi_i^t,\boldsymbol\omega_i$ & \multicolumn{2}{l}{Standard Gaussian noise}\\
$e,\ \mathcal T,\ d_i^t$ & \multicolumn{2}{l}{Ego vehicle, target set, distance to ego} & $D_i^t,\ L_i,\ t_s$ & \multicolumn{2}{l}{Dropout indicator, delay, switch time}\\
$K,\ T$ & \multicolumn{2}{l}{6 trajectory modes, 80 prediction steps} & & \multicolumn{2}{l}{}\\
\midrule
\rowcolor{tableband}
\multicolumn{3}{l}{\textbf{Noise parameters}} & \multicolumn{3}{l}{\textbf{Derived quantities}}\\
\textbf{Symbol} & \textbf{Meaning} & \textbf{Default} & \textbf{Symbol} & \textbf{Meaning} & \textbf{Definition}\\
$\lambda$ & Noise severity & 1 & $G$ & Position-to-velocity gain & 6.3\,s$^{-1}$\\
$\kappa_c$ & Class factor (V/P/C) & 1 / 1.5 / 1.3 & $\sigma_{\mathbf v},\ \sigma_{\mathbf a}$ & Velocity, acceleration std. & \cref{eq:amp,eq:accamp}\\
$\sigma_0,\ \beta$ & Position scale, range slope & 0.15\,m, 0.005 & $\alpha$ & Velocity blending weight & $\min(1,\lambda)$\\
$\rho$ & Temporal correlation & 0.8 & $q$ & Corrupted training share & \cref{eq:train}\\
$\sigma_\theta,\ \sigma_w,\ \sigma_b$ & Heading, velocity, size scales & 0.05, 0.2\,m/s, 0.05 & $W$ & Least-squares window & \cref{eq:ls}\\
$p_d,\ p_\tau,\ p_s,\ r_s$ & Drop / late / switch / radius & 0.05, 0.1, 0.05, 3\,m & $\Lambda$ & Evaluation severities & \cref{eq:mapbar}\\
\bottomrule
\end{tabular*}
\caption{Notation and defaults at $\lambda=1$. V/P/C denotes vehicle/pedestrian/cyclist.}
\label{tab:notation}
\end{table*}

We evaluate forecasting on clean and corrupted agent histories while holding map context and future ground truth fixed. This isolates the effects of tracking uncertainty on the same scenes. \Cref{tab:notation} summarizes the notation and defaults.

Each agent $i$ has the history $H_i=\{s_i^t\}_{t=-10}^{0}$. For every target $i\in\mathcal T$ the
forecaster outputs $K$ trajectories with confidences,
\begin{equation}
f_\phi(H,\mathcal M)=\{(\hat Y^k,c^k)\}_{k=1}^{K},\quad \hat Y^k=(\hat{\mathbf y}^k_1,\dots,\hat{\mathbf y}^k_T).
\end{equation}
With ground truth $Y=(\mathbf y_1,\dots,\mathbf y_T)$,
\begin{equation}
\begin{aligned}
\mathrm{minADE}&=\min_k\tfrac1T\textstyle\sum_{\tau=1}^{T}\|\hat{\mathbf y}^k_\tau-\mathbf y_\tau\|,\\
\mathrm{minFDE}&=\min_k\|\hat{\mathbf y}^k_T-\mathbf y_T\|;
\end{aligned}
\end{equation}
MR and mAP follow WOMD~\cite{ettinger2021womd} (mAP also penalizes wrong confidences $c^k$). For a corruption $C$,
\begin{equation}
\Delta\mathrm{mAP}(C)=\frac{\mathrm{mAP}(f_\phi,C(H))-\mathrm{mAP}(f_\phi,H)}{\mathrm{mAP}(f_\phi,H)},
\label{eq:delta}
\end{equation}
\begin{equation}
\begin{aligned}
\overline{\mathrm{mAP}}&=\frac{1}{|\Lambda|}\sum_{\lambda\in\Lambda}\mathrm{mAP}\big(f_\phi,C_\lambda(H)\big),\\
\Lambda&=\{0,\,.25,\,.5,\,1\}.
\end{aligned}
\label{eq:mapbar}
\end{equation}

\subsection{Assumptions}
\label{sec:assumptions}
\textbf{A1}: Fix ego localization to isolate tracking errors. \textbf{A2}: Sample errors independently across
agents. \textbf{A3}: Use Gaussian AR(1) perturbations to represent temporal smoothing; vary $\rho$ in \cref{sec:sens}.
\textbf{A4}: Allow uncertainty to increase with distance, and test $\beta{=}0$. \textbf{A5}: Estimate velocity from past
positions, with severity-dependent interpolation (\cref{eq:vel}). \textbf{A6}: Keep map and ground-truth futures
fixed to isolate history effects. \textbf{A7}: Preserve every target at $t{=}0$ to maintain a consistent evaluation
population. Together, these assumptions isolate motion-state uncertainty in the tracking-to-forecasting
interface.

\subsection{Where the noise is added}
\label{sec:where}
Write a scene as $S=(H_e,\ H_{-e},\ \mathcal M,\ Y_{\mathcal T})$: the ego history, the histories of all other agents,
the map and the future ground truth of the targets. The corruption acts \emph{only} on $H_{-e}$ (A1, A6):
\begin{equation}
\begin{aligned}
\tilde S&=\big(H_e,C_\lambda(H_{-e}),\mathcal M,Y_{\mathcal T}\big),\\
C_\lambda(H_{-e})&=\{\tilde s_i^t\}_{i\neq e,\ t\le0}.
\end{aligned}
\label{eq:scene}
\end{equation}
MTR then processes $\tilde S$ for each target $i\in\mathcal T$ in three steps.

\noindent
\emph{(i) Target frame}, built from the corrupted current state and applied to every agent state, the map and $Y_i$:
\begin{equation}
\begin{aligned}
\mathbf x'&=R(-\tilde\theta_i^0)\,(\mathbf x-\tilde{\mathbf p}_i^0),\\
\mathbf v'&=R(-\tilde\theta_i^0)\,\mathbf v,\qquad
\theta'=\theta-\tilde\theta_i^0.
\end{aligned}
\label{eq:frame}
\end{equation}
\emph{(ii) Acceleration}, computed by MTR from consecutive (corrupted) velocities, with $\mathbf a^{-10}=\mathbf a^{-9}$:
\begin{equation}
\mathbf a^t=(\mathbf v'^{\,t}-\mathbf v'^{\,t-1})/\Delta t .
\label{eq:acc}
\end{equation}
\emph{(iii) Features}, zeroed for invalid frames after \eqref{eq:acc}:
\begin{equation}
\begin{aligned}
\mathbf x_j^t=\tilde m_j^t\,\big[&\tilde{\mathbf p}_j'^{\,t},\ \tilde{\mathbf b}_j,\ \mathbf 1_{\mathrm{class},j},\ \mathbf 1_t,\\
&\sin\tilde\theta_j'^{\,t},\ \cos\tilde\theta_j'^{\,t},\ \tilde{\mathbf v}_j'^{\,t},\ \mathbf a_j^t\big].
\end{aligned}
\label{eq:feat}
\end{equation}
Velocity errors therefore affect forecasting through both
$\tilde{\mathbf v}'$ and $\mathbf a$. The forecast is compared
with the clean $Y_i'$. The corruption scheme differs between the phases:
\begin{equation}
\begin{aligned}
\tilde S &= \left\{
\begin{array}{@{}l@{\;\;}l@{}}
\big(H_e,C_\lambda(H_{-e};s),\mathcal M,Y\big)
  & \text{evaluation},\\[2pt]
\big(H_e,C_1(H_{-e};\text{fresh}),\mathcal M,Y\big)
  & \text{training, w.p.\ }q,\\[2pt]
S & \text{training, w.p.\ }1-q,
\end{array}\right.\\[3pt]
s &= \mathrm{hash}(\mathrm{ID}).
\end{aligned}
\label{eq:pipeline}
\end{equation}

\subsection{Noise model}
\label{sec:noise}
We model the tracker output as the clean history passed through six error operators,
\begin{equation}
C_\lambda=\mathcal S\circ\mathcal V\circ\mathcal B\circ\mathcal E\circ\mathcal A\circ\mathcal P,\qquad C_0=\mathrm{id},
\label{eq:compose}
\end{equation}
acting on every agent $i\neq e$: position error $\mathcal P$, heading error $\mathcal A$, velocity estimation $\mathcal E$, size
error $\mathcal B$, visibility $\mathcal V$ and identity switches $\mathcal S$. The order is part of the model: $\mathcal E$
differentiates the corrupted positions produced by $\mathcal P$, and $\mathcal V$, $\mathcal S$ act on the resulting states.

\noindent\textbf{Position error $\mathcal P$.} A temporally correlated, range-dependent Gaussian error,
\begin{equation}
\begin{aligned}
\tilde{\mathbf p}_i^t&=\mathbf p_i^t+\mathbf e_{\mathbf p,i}^t,\quad
\mathbf e_{\mathbf p,i}^t=\sigma_i^t\boldsymbol\epsilon_i^t,\\
\sigma_i^t&=\lambda\kappa_c(\sigma_0+\beta d_i^t),\\
\boldsymbol\epsilon_i^t&=\rho\boldsymbol\epsilon_i^{t-1}+\sqrt{1-\rho^2}\,\boldsymbol\eta_i^t,\quad
\boldsymbol\epsilon_i^{-10}=\boldsymbol\eta_i^{-10}.
\end{aligned}
\label{eq:pos}
\end{equation}
so that $\mathrm{Var}(\boldsymbol\epsilon_i^t)=\mathbf I_2$ and $\mathrm{Corr}(\boldsymbol\epsilon_i^t,\boldsymbol\epsilon_i^{t-1})=\rho$.

\noindent\textbf{Heading error $\mathcal A$.}
\begin{equation}
\begin{aligned}
\tilde\theta_i^t&=\mathrm{wrap}_{[-\pi,\pi)}\big(\theta_i^t+\lambda\kappa_c\sigma_\theta\zeta_i^t\big),\\
\zeta_i^t&=\rho\zeta_i^{t-1}+\sqrt{1-\rho^2}\,\nu_i^t.
\end{aligned}
\label{eq:head}
\end{equation}

\noindent\textbf{Velocity estimation $\mathcal E$.} Finite differences of corrupted past positions provide
tracker-like velocity. The weight $\alpha=\min(1,\lambda)$ moves from the clean labeled velocity at $\lambda{=}0$ to full
re-estimation for $\lambda\ge1$. If the previous frame is invalid, we retain the clean velocity.
\begin{equation}
\hat{\mathbf v}_i^t=\frac{\tilde{\mathbf p}_i^t-\tilde{\mathbf p}_i^{t-1}}{\Delta t},~~~~
\tilde{\mathbf v}_i^t=\mathbf v_i^t+\underbrace{\alpha(\hat{\mathbf v}_i^t-\mathbf v_i^t)+\lambda\sigma_w\boldsymbol\xi_i^t}_{\mathbf e_{\mathbf v,i}^t}.
\label{eq:vel}
\end{equation}

\noindent\textbf{Size error $\mathcal B$.} We apply multiplicative noise to each track's dimensions, with $\odot$ denoting element-wise multiplication:
\begin{equation}
\tilde{\mathbf b}_i=\mathbf b_i\odot\mathrm{clip}\big(\mathbf 1+\lambda\sigma_b\boldsymbol\omega_i,\,0.5,\,1.5\big).
\label{eq:size}
\end{equation}

\noindent\textbf{Visibility $\mathcal V$.} Independent frame dropout and a late track start; the current frame of every
target stays visible (A7):
\begin{align}
\tilde m_i^t&=m_i^t(1-D_i^t)\mathbb{I}[t\ge-10+L_iB_i],\quad t<0,\label{eq:drop}\\
\begin{split}
D_i^t&\sim\mathrm{Ber}(\lambda p_d),\quad B_i\sim\mathrm{Ber}(\lambda p_\tau),\\
L_i&\sim\mathcal U\{1,\dots,10\}.
\end{split}\label{eq:late}
\end{align}
Because $\mathcal V$ follows $\mathcal E$, a hidden frame still enters the difference of the next frame: $\mathcal V$ models
frames withheld from the forecaster.

\noindent\textbf{Identity switch $\mathcal S$.} With probability $\lambda p_s$ per scene, one pair $(i,j)$ is drawn uniformly
from the same-class pairs with $\tilde m_i^0\tilde m_j^0{=}1$ and $\|\tilde{\mathbf p}_i^0-\tilde{\mathbf p}_j^0\|<r_s$, and
\begin{equation}
(\tilde s_i^t,\tilde s_j^t)\leftarrow(\tilde s_j^t,\tilde s_i^t)\quad\forall t<t_s,\quad t_s\sim\mathcal U\{-9,\dots,0\}.
\label{eq:switch}
\end{equation}
Since switching follows velocity estimation, swapped positions do not trigger velocity recomputation; the boundary may still create discontinuities in motion features.

\subsection{Error propagation}
\label{sec:amp}
Position uncertainty affects both spatial location and inferred motion. We follow its propagation through velocity estimation, acceleration construction, and future extrapolation. Under a locally constant noise scale, this analysis explains how errors are amplified and motivates the controlled interventions; it does not prescribe a learned forecaster's response.

\begin{proposition}
\label{prop:velocity} Assume a locally constant scale $\sigma_i^t\approx\sigma_i^{t-1}=\sigma$, and $(\mathbf p^t-\mathbf p^{t-1})/\Delta t\approx\mathbf v^t$ for clean labels, then
$\mathbf e_{\mathbf v}^t\approx\alpha\sigma(\boldsymbol\epsilon^t-\boldsymbol\epsilon^{t-1})/\Delta t+\lambda\sigma_w\boldsymbol\xi^t$ and, per axis,
\begin{equation}
\sigma_{\mathbf v}=\sqrt{(\alpha G\sigma)^2+(\lambda\sigma_w)^2},\qquad G=\frac{\sqrt{2(1-\rho)}}{\Delta t}.
\label{eq:amp}
\end{equation}
\end{proposition}
\begin{proof}
Suppress agent and axis indices; set $a=\alpha\sigma/\Delta t$ and $b=\lambda\sigma_w$. Under the stated approximations, \eqref{eq:vel} gives $e_v^t=a(\epsilon^t-\epsilon^{t-1})+b\xi^t$. Stationarity gives unit variances and $\mathrm{Cov}(\epsilon^t,\epsilon^{t-1})=\rho$. Independence of $\xi^t$ eliminates the cross term, so $\mathrm{Var}(e_v^t)=2a^2(1-\rho)+b^2$. Substituting $a,b,G$ and taking the square root yields \eqref{eq:amp}.
\end{proof}

The gain $G$ reveals why temporal structure matters: correlated adjacent errors partly cancel, whereas rapidly varying errors are amplified. Equal spatial-error magnitudes can thus produce different velocity errors. MTR differences velocity again to construct acceleration.

\begin{corollary}
\label{cor:acceleration}
\begin{equation}
\sigma_{\mathbf a}=\sqrt{\Big(\alpha\sigma\,\frac{\sqrt{2(1-\rho)(3-\rho)}}{\Delta t^2}\Big)^2+2\Big(\frac{\lambda\sigma_w}{\Delta t}\Big)^2}.
\label{eq:accamp}
\end{equation}
\end{corollary}
\begin{proof}
Retain \cref{prop:velocity}'s assumptions, constant $\sigma$ over three frames, and temporally independent $\xi^t$. Differencing velocity errors over the frame interval gives acceleration error. Position noise contributes through a three-frame second difference, and additive velocity noise through a two-frame first difference.
The AR(1) lag-one and lag-two covariances are $\rho$ and $\rho^2$. Expanding with coefficients $(1,-2,1)$ gives variance $6-8\rho+2\rho^2=2(1-\rho)(3-\rho)$. The independent white-noise difference has variance $2$. Adding the scaled variances and taking the square root proves \eqref{eq:accamp}.
\end{proof}
For a vehicle 20\,m away at $\lambda{=}1$: $\sigma{=}0.25$\,m, $\sigma_{\mathbf v}{=}1.6$\,m/s, $\sigma_{\mathbf a}{=}23.6$\,m/s$^2$ ($2.4\,g$).

This scale reflects measurement differencing rather than physical acceleration. A constant-velocity extrapolation term next illustrates how current velocity error accumulates with prediction time.

\label{sec:prop2}
\begin{proposition}
\label{prop:extrapolation} Under the assumptions of Proposition~\ref{prop:velocity}, for the extrapolation term $\hat{\mathbf y}_\tau=\tilde{\mathbf p}^0+\tau\Delta t\,\tilde{\mathbf v}^0$,
the error $\mathbf e_{\mathbf p}^0+\tau\Delta t\,\mathbf e_{\mathbf v}^0$ has per-axis variance
\begin{equation}
\begin{aligned}
\mathrm{Var}_\tau={}&\sigma^2\big[(1+\alpha\tau)^2+(\alpha\tau)^2\\
&\quad-2\rho\alpha\tau(1+\alpha\tau)\big]
 +(\lambda\sigma_w\tau\Delta t)^2.
\end{aligned}
\label{eq:prop2}
\end{equation}
\end{proposition}
\begin{proof}
Relative to the clean extrapolation $\mathbf p^0+\tau\Delta t\,\mathbf v^0$, set $A=1+\alpha\tau$, $B=\alpha\tau$, and $c=\lambda\sigma_w\tau\Delta t$. Substitution gives $e_\tau=\sigma(A\epsilon^0-B\epsilon^{-1})+c\xi^0$ per axis. Unit variances, position covariance $\rho$, and independence of $\xi^0$ imply $\mathrm{Var}(e_\tau)=\sigma^2(A^2+B^2-2\rho AB)+c^2$. Substituting $A,B,c$ proves \eqref{eq:prop2}. This excludes deviations of the true future from constant-velocity motion.
\end{proof}

With clean velocity and no added velocity noise ($\alpha{=}0$, $\sigma_w{=}0$), the standard deviation remains $\sigma$. For $\alpha{=}1$, it grows asymptotically with slope $\sigma_{\mathbf v}$. At $\lambda{=}1$ and $\sigma{=}0.25$\,m, the 3\,s extrapolation error is 4.9\,m per axis, versus 0.25\,m with clean velocity. This describes a linear extrapolation term, not MTR's minADE; learned motion inference can remain sensitive even without explicit velocity inputs (\cref{sec:mitigation}).
Under identical corruptions, constant-velocity and MTR forecasters show relative minADE increases of 199\% and
133\%, respectively. \Cref{tab:fixes}(b) summarizes this comparison, illustrating the role of learned scene context.

\subsection{Relation to real sensors}
\label{sec:sensors}
For a 2D isotropic Gaussian error with per-axis standard deviation $\sigma_e$, $E\|\mathbf e\|=\sigma_e\sqrt{\pi/2}$.
Applying this to $\sigma$ and $\sigma_{\mathbf v}$ of a vehicle 20\,m away gives the error magnitudes summarized in \cref{tab:sensor}. Comparing them with the mean
velocity error (mAVE) on nuScenes---0.30\,m/s for a 10-sweep LiDAR detector~\cite{caesar2020nuscenes} and
0.8--1.3\,m/s for camera-based detectors~\cite{huang2021bevdet}---indicates that LiDAR magnitudes correspond to
$\lambda\approx0.35$--$0.4$ and camera magnitudes to $\lambda\approx0.6$--$0.8$. This is a magnitude comparison for one representative agent; real errors need not be Gaussian or AR(1).
nuScenes mAVE is per-detection; tracked-history correlations require separate validation (\cref{sec:sens}). The default $\lambda=1$ is a stronger stress test.

\begin{table}[t]
\centering\footnotesize
\setlength{\tabcolsep}{2.5pt}
\begin{tabular}{l cc l c}
\toprule
\rowcolor{tableband}
$\lambda$ & $E\|\mathbf e_{\mathbf p}\|$ & $E\|\mathbf e_{\mathbf v}\|$ & Comparable real & $\Delta$mAP \\
\rowcolor{tableband}
 & (m) & (m/s) & system (mAVE, m/s) & (measured) \\
\midrule
0.25 & 0.08 & 0.14 & & $-$12.0\% \\
0.35 & 0.11 & 0.26 & LiDAR, 10 sweeps (0.30) & $-$20.4\% \\
0.5  & 0.16 & 0.51 & & $-$36.6\% \\
0.75 & 0.24 & 1.13 & camera-based (0.8--1.3) & $-$57.8\% \\
1    & 0.31 & 2.00 & & $-$68.6\% \\
2    & 0.63 & 3.99 & & $-$85.0\% \\
\bottomrule
\end{tabular}
\caption{Mean position and velocity errors for a vehicle 20\,m away, from \cref{eq:pos,eq:amp}, with comparable detector errors and clean-trained MTR's measured mAP change.}
\label{tab:sensor}
\end{table}

\subsection{Decomposition and training objectives}
\label{sec:decomp}
The qualitative comparison in \cref{fig:qual} illustrates how position jitter changes the apparent motion of an otherwise stationary target. To separate the effects of displacement and inferred motion, three corruptions share the draws $\boldsymbol\epsilon$ of \cref{eq:pos} and differ only in the input (all other errors off):
\begin{equation}
C_{\mathrm{pos}}:(\tilde{\mathbf p},\mathbf v),\quad C_{\mathrm{vel}}:(\mathbf p,\tilde{\mathbf v}),\quad C_{\mathrm{both}}:(\tilde{\mathbf p},\tilde{\mathbf v}),
\label{eq:decomp}
\end{equation}
\textit{i.e.}, $C_{\mathrm{pos}}$ has $\alpha{=}0$, $\sigma_w{=}0$ in \eqref{eq:prop2}. All models minimize
\begin{equation}
\min_\phi\ \mathbb E_{S}\Big[(1-q)\,\ell\big(f_\phi(S)\big)+q\,\mathbb E\,\ell\big(f_\phi(\tilde S_1)\big)\Big],
\label{eq:train}
\end{equation}
with the MTR loss $\ell$ and $\tilde S_1$ from \eqref{eq:scene} at $\lambda{=}1$: $q{=}0$ (\emph{clean-trained}), $q{=}1$
(\emph{noise-aug}), $q{=}0.5$ (\emph{mixed}); the \emph{no-velocity} model uses $q{=}0$ and $\mathbf v\equiv\mathbf 0$. The
test-time least-squares velocity over a window of $W$ frames is
\begin{equation}
\hat{\mathbf v}^{\mathrm{LS}}=\argmin_{\mathbf v}\ \min_{\mathbf a}\ \sum_{t=-W+1}^{0}\tilde m^t\,\|\tilde{\mathbf p}^t-\mathbf a-\mathbf v\,t\Delta t\|^2.
\label{eq:ls}
\end{equation}

\section{Numerical experiments}
\label{sec:setup}
\subsection{Settings}
\noindent\textbf{Data.} We use WOMD v1.1~\cite{ettinger2021womd}: 24{,}265 training scenes (first 50 of 1{,}000 shards,
approximately 5\%) and 14{,}610 validation scenes (first 50 of 150 shards). Evaluation covers 63{,}646 target
agents: 54{,}940 vehicles, 6{,}888 pedestrians, and 1{,}818 cyclists. Metrics use the evaluation code released
with MTR.

\noindent\textbf{Model and training.} The four configurations use MTR~\cite{shi2022mtr} with AdamW at an initial learning
rate of $10^{-4}$, halved at epochs 22, 24, 26 and 28, for 30 epochs. Batch size is six over $3\times$ RTX A2000
GPUs (12\,GB each), taking approximately 27 hours per model.

\noindent\textbf{Protocol.} Clean-trained, noise-augmented, mixed and velocity-free models follow \eqref{eq:train}.
Evaluation uses matched corruptions across severities 0, 0.25, 0.5, 1, 2 and 3. The design also isolates
individual error operators and paired position--velocity corruptions. All models receive the same data and
training budget. Each configuration is trained once; three evaluation-noise seeds assess corruption sampling
stability. Additional controls reuse these checkpoints.

\begin{table*}[t]
\centering\footnotesize
\setlength{\tabcolsep}{4pt}
\renewcommand{\arraystretch}{1.0}
\begin{tabular*}{\textwidth}{@{\extracolsep{\fill}}l cccc @{\hspace{14pt}} ccc@{}}
\toprule
 & \multicolumn{4}{c}{Overall forecasting performance} & \multicolumn{3}{c}{Class-specific mAP $\uparrow$}\\
\cmidrule(lr){2-5}\cmidrule(l){6-8}
MTR configuration & mAP $\uparrow$ & minADE (m) $\downarrow$ & minFDE (m) $\downarrow$ & MR $\downarrow$ & Vehicle & Pedestrian & Cyclist \\
\midrule
\multicolumn{8}{@{}l@{}}{\makebox[0pt][l]{\colorbox{black!7}{\makebox[\dimexpr\textwidth-2\fboxsep\relax][l]{\strut\textbf{Clean input ($\lambda=0$)}}}}}\strut \\

Clean-trained & \textbf{0.277} & \underline{0.783} & \underline{1.618} & \underline{0.210} & \underline{0.317} & \textbf{0.312} & 0.201 \\
Noise-aug & 0.195 & 0.945 & 1.874 & 0.258 & 0.247 & 0.192 & 0.146 \\
Mixed & \textbf{0.277} & \textbf{0.781} & \textbf{1.613} & \textbf{0.203} & \textbf{0.322} & 0.305 & \underline{0.205} \\
No-velocity & \underline{0.271} & 0.798 & 1.662 & 0.216 & 0.280 & \underline{0.311} & \textbf{0.221} \\
\addlinespace[2pt]
\multicolumn{8}{@{}l@{}}{\makebox[0pt][l]{\colorbox{black!7}{\makebox[\dimexpr\textwidth-2\fboxsep\relax][l]{\strut\textbf{Tracking noise ($\lambda=0.5$)}}}}}\strut \\

Clean-trained & 0.175 & 1.081 & 2.016 & 0.303 & 0.213 & 0.178 & 0.136 \\
Noise-aug & \underline{0.198} & \underline{0.959} & \underline{1.811} & \underline{0.250} & \underline{0.256} & \underline{0.189} & \underline{0.149} \\
Mixed & \textbf{0.220} & \textbf{0.922} & \textbf{1.757} & \textbf{0.233} & \textbf{0.270} & \textbf{0.220} & \textbf{0.170} \\
No-velocity & 0.146 & 1.299 & 2.279 & 0.358 & 0.186 & 0.147 & 0.104 \\
\addlinespace[2pt]
\multicolumn{8}{@{}l@{}}{\makebox[0pt][l]{\colorbox{black!7}{\makebox[\dimexpr\textwidth-2\fboxsep\relax][l]{\strut\textbf{Tracking noise ($\lambda=1$) --- default severity}}}}}\strut \\

Clean-trained & 0.087 & 1.826 & 3.086 & 0.494 & 0.123 & 0.063 & 0.074 \\
Noise-aug & \textbf{0.166} & \textbf{1.115} & \textbf{1.949} & \textbf{0.285} & \textbf{0.228} & \textbf{0.146} & \underline{0.124} \\
Mixed & \underline{0.163} & \underline{1.140} & \underline{1.999} & \underline{0.290} & \underline{0.219} & \underline{0.143} & \textbf{0.126} \\
No-velocity & 0.074 & 2.042 & 3.325 & 0.527 & 0.105 & 0.061 & 0.056 \\
\addlinespace[2pt]
\multicolumn{8}{@{}l@{}}{\makebox[0pt][l]{\colorbox{black!7}{\makebox[\dimexpr\textwidth-2\fboxsep\relax][l]{\strut\textbf{Tracking noise ($\lambda=2$)}}}}}\strut \\

Clean-trained & 0.041 & 2.761 & 4.396 & 0.643 & 0.063 & 0.028 & 0.033 \\
Noise-aug & \textbf{0.112} & \textbf{1.552} & \textbf{2.431} & \textbf{0.402} & \textbf{0.157} & \textbf{0.090} & \textbf{0.089} \\
Mixed & \underline{0.106} & \underline{1.597} & \underline{2.490} & \underline{0.411} & \underline{0.149} & \underline{0.084} & \underline{0.084} \\
No-velocity & 0.029 & 3.270 & 5.148 & 0.700 & 0.045 & 0.017 & 0.026 \\
\addlinespace[2pt]
\multicolumn{8}{@{}l@{}}{\makebox[0pt][l]{\colorbox{black!7}{\makebox[\dimexpr\textwidth-2\fboxsep\relax][l]{\strut\textbf{Tracking noise ($\lambda=3$)}}}}}\strut \\

Clean-trained & 0.023 & 3.500 & 5.402 & 0.729 & 0.038 & 0.015 & 0.016 \\
Noise-aug & \textbf{0.071} & \underline{2.175} & \underline{3.216} & \underline{0.537} & \textbf{0.093} & \textbf{0.050} & \textbf{0.069} \\
Mixed & \underline{0.064} & \textbf{2.165} & \textbf{3.151} & \textbf{0.535} & \underline{0.091} & \underline{0.048} & \underline{0.052} \\
No-velocity & 0.015 & 4.290 & 6.628 & 0.785 & 0.026 & 0.007 & 0.012 \\
\bottomrule
\end{tabular*}
\caption{Forecasting accuracy on WOMD. Each $\lambda$ block compares identical test corruptions ($0$: clean; larger: stronger noise). \textbf{Bold}/\underline{underline}: best/second-best distinct value within each block and column; ties share formatting. $\uparrow$/$\downarrow$: higher/lower is better. MR: miss rate. Mixed uses 50\% clean training histories; No-velocity omits explicit velocity input.}
\label{tab:main}
\end{table*}

\begin{figure*}[t]
\centering
\includegraphics[width=\textwidth]{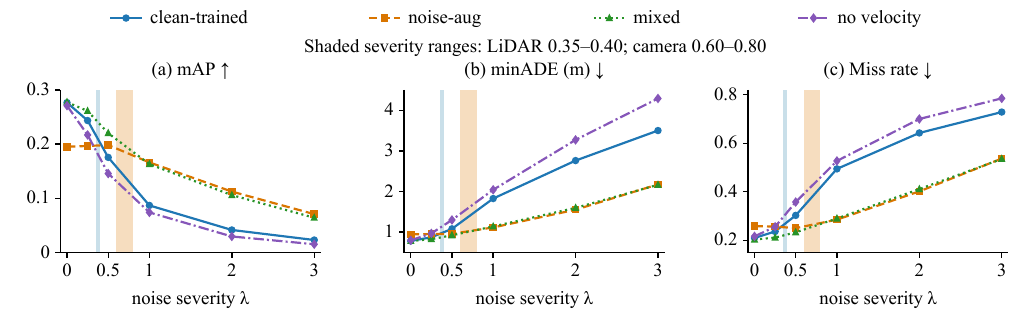}
\caption{Forecasting accuracy under tracking noise. Shading marks severity ranges comparable in magnitude to published LiDAR and camera velocity errors in \cref{tab:sensor}.}
\label{fig:degradation}
\end{figure*}


\subsection{Forecasting degradation and error attribution}
\label{sec:results}
\noindent\textbf{(i) Tracking-noise magnitude.} Clean-trained mAP is 0.244/0.175/0.087 at $\lambda=0.25/0.5/1$, versus 0.277 on clean input: reductions of 12\%/37\%/69\%. \Cref{tab:main,fig:degradation} summarize these results. At $\lambda=0.35/0.75$, mAP is 0.2202/0.1168 ($-$20.4\%/$-$57.8\%), contextualized by the detector-error magnitudes in \cref{tab:sensor}. At $\lambda=1$, minADE rises from 0.78 to 1.83\,m; mAP across three evaluation-noise seeds is $0.085\pm0.001$.

\noindent\textbf{(ii) Error-channel attribution.} Position jitter identifies the dominant tracking-error channel. At $\lam{=}1$, position jitter
induces a 66.1\% relative mAP reduction, compared with 68.6\% when all noise operators are active. \Cref{tab:ablation} summarizes the tested isolated error operators. Heading jitter and added velocity white noise produce reductions of 16.8\% and 11.0\%,
respectively. Frame dropout, delayed starts, and identity switching have smaller effects under the evaluated
model. \Cref{sec:mechanism} separates the displacement from the velocity re-estimated from the same positions.

\begin{table}[t]
\centering\footnotesize
\setlength{\tabcolsep}{2.5pt}
\begin{tabular}{l cccc}
\toprule
\rowcolor{tableband}
 & Clean-trained & Noise-aug & Mixed & No velocity \\
\midrule
mAP on clean input & 0.277 & 0.195 & 0.277 & 0.271 \\
\midrule
\rowcolor{tableband}
\multicolumn{5}{l}{$\Delta$mAP (\%), single error type at $\lam{=}1$:}\\
Position jitter$^\dagger$ & $-$66.1 & $-$10.6 & $-$38.5 & $-$66.3 \\
Heading jitter & $-$16.8 & $-$2.8 & $-$7.9 & $-$21.5 \\
Velocity white noise & $-$11.0 & $+$2.7 & $-$6.6 & n/a \\
Late initialization & $-$0.7 & $+$0.8 & $-$0.2 & $-$2.3 \\
Frame dropout & $-$0.6 & $+$0.1 & $+$0.3 & $-$1.9 \\
Identity switch & $-$0.3 & 0.0 & $-$0.4 & $-$1.8 \\
\midrule
All errors & $-$68.6 & $-$14.8 & $-$41.3 & $-$72.7 \\
\bottomrule
\end{tabular}
\caption{Each error type in isolation, relative to the same model on clean input. The no-velocity model
receives no velocity input (n/a). $^\dagger$Includes the velocity re-estimated from the jittered positions
whose separate effects are summarized in \cref{tab:mechanism}.}
\label{tab:ablation}
\end{table}

\subsection{Velocity re-estimation dominates}
\label{sec:mechanism}

\begin{figure}[t]
\centering
\includegraphics[width=0.95\linewidth]{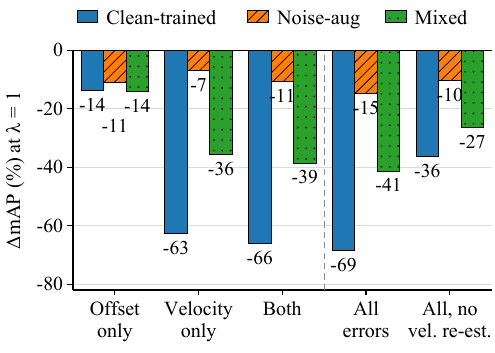}
\caption{Paired position--velocity interventions at $\lambda=1$, corresponding to \cref{tab:mechanism}. The velocity intervention includes derived acceleration.}
\label{fig:mechanism}
\end{figure}

\noindent\textbf{(iii) Velocity re-estimation.} Clean-position finite differences (FD) change mAP from 0.2766 to 0.2764 (clean-trained) and 0.2774 to 0.2769 (mixed). At $\lambda=0.35,0.5,0.75$, re-estimated velocity and derived acceleration reduce clean-trained mAP by 15.3\%, 28.1\%, and 50.7\%, versus 2.1\%, 4.0\%, and 8.1\% for offsets. At $\lambda=1$, losses are 62.7\% versus 13.9\% (\cref{tab:mechanism,fig:mechanism}); velocity-only/acceleration-only feature changes yield 60.5\%/47.1\%, with non-additive effects. Disabling re-estimation under full corruption reduces the loss from 68.6\% to 36.4\%, recovering approximately 47\%.

\noindent\emph{Kalman-filter control.} With only position noise, paired draws (seed 0), and $\alpha=1$ rather than the default blend, we compare FD with a causal constant-velocity KF. It models AR(1) noise using injected scales and correlation, initializes velocity from first valid labels, and uses process intensities 2/1/2 $\mathrm{m}^2/\mathrm{s}^3$ for vehicles/pedestrians/cyclists. Acceleration follows each velocity estimate. At $\lambda=1$, FD/KF-velocity/KF-position-and-velocity yield mAP 0.0936/0.1205/0.1242 (clean-trained) and 0.1705/0.1522/0.1570 (mixed). KF also improves clean-trained mAP at $\lambda=0.5,0.75$, but not mixed mAP. Degradation persists with this KF; known noise parameters and labeled initialization limit transfer to real trackers. A clean-position KF baseline remains untested.

\begin{table}[t]
\centering\footnotesize
\setlength{\tabcolsep}{2.5pt}
\begin{tabular}{l cc cc}
\toprule
\rowcolor{tableband}
 & \multicolumn{2}{c}{Clean-trained} & Noise-aug & Mixed \\
\cmidrule(lr){2-3}\cmidrule(lr){4-4}\cmidrule(lr){5-5}
\rowcolor{tableband}
Input corruption ($\lam{=}1$) & $\Delta$mAP & $\Delta$minADE & $\Delta$mAP & $\Delta$mAP \\
\midrule
Position offset only & $-$13.9 & $+$24.7 & $-$11.0 & $-$14.0 \\
Re-derived motion$^\dagger$ & $\mathbf{-62.7}$ & $\mathbf{+101.2}$ & $-$6.8 & $-$35.7 \\
Both (= position jitter) & $-$66.1 & $+$122.9 & $-$10.6 & $-$38.5 \\
\midrule
All errors & $-$68.6 & $+$133.2 & $-$14.8 & $-$41.3 \\
All errors, no velocity re-est. & $-$36.4 & $+$50.3 & $-$10.3 & $-$26.5 \\
\bottomrule
\end{tabular}
\caption{Paired position--velocity interventions: relative changes (\%) from clean input. $^\dagger$Velocity and derived acceleration.}
\label{tab:mechanism}
\end{table}

\subsection{Where motion-state reliability matters most}
\begin{figure}[t]
\centering
\includegraphics[width=0.95\linewidth]{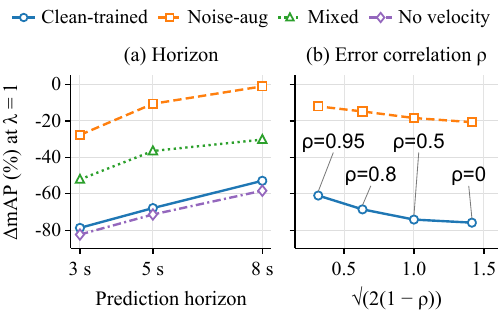}
\caption{Relative mAP change at $\lambda=1$ versus (a) prediction horizon and (b) temporal correlation $\rho$, expressed as $\sqrt{2(1-\rho)}$.}
\label{fig:horizon_sens}
\end{figure}

\noindent\textbf{(iv) Horizon and class sensitivity.} Motion-state uncertainty is especially consequential for short-horizon and pedestrian
forecasting. \Cref{fig:horizon_sens}(a) shows that the relative mAP reduction reaches 78.8\% at a 3\,s horizon
versus 52.9\% at 8\,s for clean-trained MTR. Pedestrian predictions show a 79.7\% relative mAP reduction, compared with 61.2\%
for vehicles; even with uniform class noise scales, pedestrians remain more sensitive, with a 72.3\% reduction. \Cref{tab:breakdown}(a) summarizes this class comparison. The distance-stratified results in \cref{tab:breakdown}(b) show that minADE increases with target range, from 59.3\% within 10\,m to 106.6\% beyond 50\,m. Notably, nearby pedestrians already show a 125.7\% minADE
increase, so reliable local motion estimates matter for safety-relevant interactions.

\begin{table}[t]
\centering\footnotesize
\setlength{\tabcolsep}{2.6pt}
\begin{tabular}{l ccccc}
\toprule
\rowcolor{tableband}
\multicolumn{6}{l}{\emph{(a) Class}: $\Delta$mAP (\%) at $\lam{=}1$}\\
 & Veh. & Ped. & Cyc. & & \\
Clean, default $\kappa_c$ & $-$61.2 & $-$79.7 & $-$63.2 & & \\
Clean, uniform $\kappa_c{=}1$ & $-$60.8 & $-$72.3 & $-$59.2 & & \\
Aug, default $\kappa_c$ & $-$7.6 & $-$23.7 & $-$15.4 & & \\
Aug, uniform $\kappa_c{=}1$ & $-$7.6 & $-$10.5 & $-$7.5 & & \\
\midrule
\rowcolor{tableband}
\multicolumn{6}{l}{\emph{(b) Distance to ego}: $\Delta$minADE (\%) at $\lam{=}1$}\\
 & 0--10 & 10--20 & 20--30 & 30--50 & $>$50\,m \\
\#agents & 6988 & 12242 & 11871 & 19503 & 13042 \\
Clean-trained & $+$59.3 & $+$78.2 & $+$79.9 & $+$91.2 & $+$106.6 \\
\quad pedestrians & $+$125.7 & $+$131.7 & $+$168.0 & $+$212.0 & $+$232.3 \\
Noise-aug & $+$1.0 & $+$6.1 & $+$6.5 & $+$8.8 & $+$12.7 \\
\bottomrule
\end{tabular}
\caption{Breakdown of the degradation at $\lam{=}1$ relative to the same model on clean input.
(b) uses plain per-agent displacement errors (6 modes).}
\label{tab:breakdown}
\end{table}

\subsection{Mechanism-guided robust training}
\label{sec:mitigation}
\noindent\textbf{(v) Balanced training.} Balanced clean-and-corrupted training improves robustness while preserving clean-input
accuracy. With $q{=}0.5$ in \eqref{eq:train}, mixed training raises the mean mAP over the selected severity set
$\Lambda$ defined in \eqref{eq:mapbar} from 0.196 to 0.230 ($+$18\%), while both the mixed and clean-trained models achieve
0.277 mAP on clean inputs.

\noindent\emph{Operating regimes.} Fully corrupted training ($q{=}1$) emphasizes higher-severity noise, achieving mAP
values of 0.166 at $\lam{=}1$ and 0.112 at $\lam{=}2$. Balanced training instead combines clean-input accuracy with
the strongest performance at low and moderate severities ($\lam\le0.5$). The share $q$ thus selects the
operating range.

\noindent\emph{Velocity-input ablation.} The no-velocity model achieves 0.271 mAP on clean inputs, demonstrating that
useful motion information can be inferred from positions. Position jitter produces a 66.3\% relative mAP
reduction for this model, as summarized in \cref{tab:ablation}. This is consistent with the sensitivity arising from motion-state
estimation rather than from the explicit velocity feature alone.

\noindent\emph{Causal smoothing.} For the least-squares estimator in \eqref{eq:ls}, an 11-frame window changes mAP from 0.087 to 0.093 at $\lam{=}1$ and from 0.277 to 0.228 on clean input. \Cref{tab:fixes}(a) shows the trade-off between noise suppression and responsiveness to acceleration and turning.

\begin{table}[t]
\centering\small
\setlength{\tabcolsep}{4pt}
\begin{tabular}{l ccc}
\toprule
\rowcolor{tableband}
\multicolumn{4}{l}{\emph{(a) Test-time least-squares velocity}: mAP}\\
 & $\lam{=}0$ & $\lam{=}1$ & $\lam{=}2$ \\
Clean-trained, raw velocity & \textbf{0.277} & 0.087 & 0.041 \\
\quad + LS velocity, $W{=}5$ & 0.262 & 0.091 & -- \\
\quad + LS velocity, $W{=}11$ & 0.228 & 0.093 & 0.047 \\
Noise-aug, raw velocity & 0.195 & \textbf{0.166} & -- \\
\quad + LS velocity, $W{=}11$ & 0.179 & 0.150 & -- \\
\midrule
\rowcolor{tableband}
\multicolumn{4}{l}{\emph{(b) Constant-velocity extrapolation vs.\ MTR}: minADE (m)}\\
 & $\lam{=}0$ & $\lam{=}1$ & $\lam{=}3$ \\
Constant velocity & 3.29 & 9.86 & 26.56 \\
MTR (clean-trained) & 0.78 & 1.83 & 3.50 \\
\bottomrule
\end{tabular}
\caption{(a) Test-time least-squares velocity smoothing; (b) constant-velocity versus MTR forecasting.}
\label{tab:fixes}
\end{table}

\subsection{Robustness of the findings to the noise model}
\label{sec:sens}
\noindent\emph{Temporal correlation.} Position errors with AR(1) correlation $\rho$ yield the amplification
$G=\sqrt{2(1-\rho)}/\Delta t$ derived in \eqref{eq:amp}. \Cref{fig:horizon_sens}(b) shows the expected trend: at $\lam{=}1$, the
relative mAP reduction increases from 61.0\% at $\rho{=}0.95$ to 75.9\% for independent frame noise ($\rho{=}0$).
Independent per-frame noise therefore yields larger losses than temporally correlated, tracker-like noise.

\noindent\emph{Distance scaling.} Removing the distance-dependent term ($\beta{=}0$) preserves the main sensitivity:
clean-trained MTR shows a 54.9\% relative mAP reduction at $\lam{=}1$.

\noindent\emph{Local prediction errors.} Within 10\,m of the ego vehicle at $\lambda=1$, clean-trained MTR's minADE rises from 1.35 to 2.15\,m and minFDE from 3.03 to 4.38\,m. Nearby pedestrian minFDE rises from 1.67 to 3.19\,m. These open-loop errors quantify forecast degradation, without measuring collision risk or planner behavior.

\subsection{Discussion and implications}
\label{sec:discussion}
\noindent\textbf{Tracking--forecasting interface.}
Temporal error structure and estimation procedure affect velocity consistency and forecast sensitivity; these should complement position accuracy in tracking evaluation.

\noindent\textbf{Operating conditions and driving decisions.}
The training mixture should reflect deployment conditions. Open-loop metrics establish forecasting sensitivity; safety and progress require closed-loop evaluation under realistic sensing and interaction.

\noindent\textbf{Scope and next steps.}
Evidence covers one MTR training run per configuration on approximately 5\% of WOMD. Training variability, other forecasters, and real histories (WOMD-LiDAR~\cite{chen2023womdlidar}, EgoTraj-Bench~\cite{liu2025egotraj}) remain untested. Magnitude-referenced synthetic noise excludes shared ego-pose and timing errors.

\section{Conclusion}
\label{sec:conclusion}
We studied tracking-noise propagation in motion forecasting using structured corruption modeling, closed-form analysis, and paired input interventions. For MTR on WOMD, velocity re-estimation is the dominant tested pathway from position noise to forecasting degradation under the synthetic corruption model. Balanced training on clean and corrupted histories improves robustness while matching the clean-trained baseline's reported clean-input mAP. These findings highlight the importance of motion-state construction at the tracking-forecasting interface. Future work should validate these findings using real tracker outputs, additional forecasters, and closed-loop driving evaluations.

\vspace{0.05in}
\noindent\textbf{Acknowledgment.}
This work is partially supported by the National Science Foundation under
Grant DMS-2603464. 
The authors used AI tools to improve the writing and
clarity of the manuscript. All revisions were reviewed by the
authors, who take full responsibility for the final content.

{
    \small
    \bibliographystyle{ieeenat_fullname}
    \bibliography{references}
}
\end{document}